\documentclass{article}
\usepackage{microtype}
\usepackage{graphicx}
\usepackage{booktabs}
\usepackage{amsmath}
\usepackage{amssymb}
\usepackage{hyperref}
\usepackage[accepted]{mlsys2025}
\makeatletter
\renewcommand{\Notice@String}{}
\makeatother
\usepackage{multirow}

\mlsystitlerunning{SpeCo: A Unified Training System for Speculative Drafters}

\begin{document}
\twocolumn[
\mlsystitle{SpeCo: Unifying Draft Model Training for Speculative Decoding}
\mlsyssetsymbol{equal}{*}
\mlsyssetsymbol{corresponding}{\textdagger}
\begin{mlsysauthorlist}
\mlsysauthor{Peixiang Tan}{equal,cmb}
\mlsysauthor{Shuang Li}{equal,cmb}
\mlsysauthor{Runping Chen}{equal,huawei}
\mlsysauthor{Shuai Yuan}{huawei}
\mlsysauthor{Jihuan Li}{cmb}
\mlsysauthor{Yiran Xiong}{cmb}\\
\mlsysauthor{Hengan Zhou}{huawei}
\mlsysauthor{Minjie Zhang}{huawei}
\mlsysauthor{Zeyong Cai}{huawei}
\mlsysauthor{Yunxing Chen}{cmb}
\mlsysauthor{Beirong Zhou}{huawei,corresponding}
\mlsysauthor{Meiqing Zhang}{cmb,corresponding}
\end{mlsysauthorlist}
\mlsysaffiliation{cmb}{China Merchants Bank, Shenzhen, China}
\mlsysaffiliation{huawei}{Huawei, Shenzhen, China}
\mlsyscorrespondingauthor{Beirong Zhou}
  {zhoubeirong@huawei.com}
\mlsyscorrespondingauthor{Meiqing Zhang}
  {zhangmq@cmbchina.com}
\mlsyskeywords{Speculative Decoding, Drafter Training, Reinforcement Learning, Systems}
\vskip 0.3in
\begin{abstract}
Speculative decoding accelerates large language model (LLM)
inference and rollout-intensive workflows such as reinforcement
learning (RL). However, newly released target models require
standalone drafter training, while policy updates during RL
may rapidly degrade fixed drafters. We introduce \textbf{SpeCo},
a unified framework supporting both standalone pre-training
and online co-training alongside iteratively updated RL policies.
For standalone training, SpeCo decouples target feature generation
from drafter optimization via asynchronous execution and
reference-based delivery. For online co-training, SpeCo reuses
rollout responses and captures target features during existing
old-policy computations, eliminating redundant forward passes.
Furthermore, acceptance-guided control and coordinated weight
publication minimize adaptation overhead across synchronous and
asynchronous RL, while Bubble Time overlaps drafter updates with
rollout idle windows. By reusing RL computation and hiding
adaptation overhead, SpeCo accelerates RL training while producing
an optimized drafter on the fly. Experiments with Qwen3-8B
demonstrate that SpeCo achieves rollout and end-to-end training-step
speedups of $2.80\times$ and $1.50\times$ on GPUs, and
$2.68\times$ and $1.58\times$ on NPUs, respectively, including
all online adaptation costs. In standalone training, SpeCo matches
mainstream acceptance lengths across two hardware platforms and
five datasets, while timing measurements further exhibit modestly
lower training step latency and reduced data waiting overhead. Code is released at \url{https://github.com/verl-project/verl-SpeCo}.
\end{abstract}
]
\printAffiliationsAndNotice{}

\section{Introduction}
\label{sec:introduction}

Speculative decoding accelerates large language model (LLM)
inference by using a lightweight drafter to propose tokens for
parallel verification by a target model~\cite{specdec}. Its benefits
extend to rollout-intensive workflows, including reinforcement
learning (RL), where generation interleaves or overlaps with policy
optimization~\cite{hybridflow,das}. Rollout acceleration has also
been explored in visual on-policy distillation
(OPD)~\cite{visualopd}. Long reasoning responses further increase
the importance of efficient generation during post-training.

Deploying learned drafters introduces two related training
challenges. First, newly released target models may lack compatible
drafters, requiring standalone training with target-side supervision,
such as the features used by EAGLE-3~\cite{eagle3}. Infrastructure
such as Speculators supports this training~\cite{speculators},
but feature production and drafter optimization differ in resource
requirements and processing rates. Coupling them in lockstep can
leave hardware resources idle, motivating efficient feature
generation, delivery, and consumption.

Second, an initially trained drafter may become less effective
during RL as policy updates change the target distribution.
Online adaptation can mitigate this mismatch~\cite{respec}, but
adds feature collection, optimization, and weight publication
costs. Higher acceptance length alone is insufficient: the saved
rollout time must exceed the adaptation overhead.

These requirements motivate a unified framework supporting both
fixed-target standalone training and online co-training with an
evolving RL policy. The workflows share optimization and
checkpointing primitives but require different controls over
data supply, resource allocation, and weight synchronization.

We introduce \textbf{SpeCo}, a unified drafter training system
supporting both workflows through shared training backends and
workflow-specific scheduling (Section~\ref{sec:design}). A standalone
checkpoint can initialize subsequent co-training, while either
workflow can also operate independently.

For standalone training, SpeCo decouples target feature generation
from drafter optimization through asynchronous producer--consumer
execution. Reference-based delivery, multiprocess batch preparation,
and bounded prefetching overlap data processing with training.
For online co-training, SpeCo reuses rollout responses and captures
target features during existing old-policy log-probability
computations, avoiding an additional full-batch target forward pass.
Acceptance-guided control and coordinated weight publication
limit adaptation overhead in synchronous and asynchronous RL.
Bubble Time further overlaps drafter updates with idle windows
during synchronous rollouts. Together, these mechanisms reduce
RL execution time and the incremental cost of drafter adaptation,
producing a drafter aligned with the evolving actor without
requiring a separate post-RL training stage.

We evaluate SpeCo with Qwen3-8B on GPU and NPU platforms
(Section~\ref{sec:evaluation}). Relative to synchronous
non-speculative baselines, synchronous co-training achieves
rollout and end-to-end training-step speedups of $1.87\times$ and
$1.31\times$ on GPUs, while Train+Freeze achieves $1.78\times$
and $1.38\times$ on NPUs. Asynchronous Train+Freeze achieves
end-to-end speedups of $1.50\times$ and $1.58\times$, respectively,
against the same synchronous baselines (Table~\ref{tab:rl-sync}).
Standalone training achieves acceptance lengths comparable to
a mainstream drafter training framework across five datasets
and both platforms. Timing measurements also show modestly
lower training step time and data waiting overhead
(Section~\ref{sec:speculators}).

Our contributions are:
\begin{itemize}
    \item \textbf{Unified drafter training.}
    We provide shared training infrastructure for fixed-target
    standalone training and online adaptation to evolving RL
    policies, with common training backends and workflow-specific
    scheduling.

    \item \textbf{Efficient data pipelines and training schedules.}
    We decouple supervision generation from consumption in
    standalone training. In co-training, feature reuse,
    acceptance-guided control, idle-window training, and coordinated
    weight publication reduce adaptation overhead, accelerating
    RL while producing a drafter aligned with the evolving actor.

    \item \textbf{Cross-platform evaluation.}
    We demonstrate net end-to-end RL training gains on GPUs and
    NPUs, including online adaptation overhead, alongside
    competitive standalone acceptance lengths and modest
    improvements in training efficiency.
\end{itemize}

\section{Background and Related Work}
\label{sec:background}

Rollout generation is a major cost in on-policy RL, especially
for long reasoning responses~\cite{hybridflow,respec}.
Speculative decoding uses a lightweight drafter $q$ to propose
tokens for parallel verification by the target model, reducing
sequential target execution while preserving its distribution
under exact verification~\cite{specdec,specsampling}.
Its effectiveness is commonly characterized by acceptance rate
$\alpha$, the fraction of proposed tokens accepted, and acceptance
length $\tau$, the expected tokens emitted per verification step.

Drafter construction and training vary across methods.
Medusa and Hydra use multiple prediction heads~\cite{medusa,hydra};
EAGLE and EAGLE-3 exploit target features~\cite{eagle,eagle3};
DFlash and P-EAGLE enable parallel multi-token
prediction~\cite{dflash,peagle}.
DSpark combines parallel generation with lightweight sequential
modeling and confidence-scheduled verification~\cite{dspark}.
These methods differ in their input features, token dependencies,
and training objectives.
Their RL benefit also depends on execution configuration and
drafter--target agreement: drafting and verification incur
costs~\cite{specinfer,specperf}, while policy updates can weaken
agreement with a fixed drafter~\cite{respec,fastgrpo}.

\subsection{Drafter Adaptation under an Evolving Policy}

Learned drafters are typically trained against a fixed target
model~\cite{eagle,eagle3}, whereas in RL post-training the target
is an actor policy $\pi_t$ that changes through successive updates.
A fixed drafter may become misaligned with the evolving actor,
reducing $\alpha$ and $\tau$~\cite{respec,fastgrpo}.
Generating the same number of tokens then requires more
verification rounds, while drafting and verification still
incur computation.
If these costs exceed the decoding time saved, speculation
can become slower than decoding without it~\cite{fastgrpo}.
Its benefit depends on both model agreement and execution
conditions, including concurrency and drafting configuration.
This motivates updating the drafter using supervision from the
evolving actor, a setting we refer to as co-training.

Online Speculative Decoding~\cite{onlinespec} uses knowledge
distillation to adapt drafters to serving queries.
It focuses on query-distribution shifts rather than target-policy updates during RL.
ReSpec~\cite{respec} combines dynamic speculation configuration
with reward-weighted online distillation to maintain drafter
alignment with the evolving actor.
FastGRPO~\cite{fastgrpo} combines concurrency-aware speculation
with online draft learning during Group Relative Policy
Optimization (GRPO).
Its algorithm updates the drafter from target-model feedback
at each GRPO iteration, without specifying how scheduling
should respond to observed adaptation gains.

\subsection{The Cost of Online Adaptation}

Online adaptation incurs costs for supervision collection,
drafter optimization, and weight publication---transferring
updated drafter weights to rollout workers and activating them
for generation.
Hidden states or logits may require additional target forward
passes; even when reused from existing computation, their
retention and transfer incur memory and communication overhead.
Optimization can also compete with generation and policy training
for resources.
ReSpec~\cite{respec} amortizes optimization through periodic
updates overlapped with generation, but uses a configured
interval without an explicit adjustment rule based on adaptation
gains.
Taming the Long-Tail (TLT)~\cite{tlt} trains on idle rollout workers,
reusing target hidden states and buffering features across steps.
The training completed within these windows depends on their
duration and the workers available.

Frequent updates can improve drafter freshness but increase
training and publication costs; less frequent updates allow
greater staleness.
Execution overlap can hide latency, but does not eliminate
resource consumption or weight-activation coordination.
Efficient co-training therefore requires joint control of
collection, update scheduling, and publication: longer acceptance
lengths alone do not guarantee lower end-to-end RL training time.

\subsection{Standalone Drafter Training}

Newly released target models may lack compatible drafter
checkpoints, motivating standalone training for inference
acceleration.
A drafter trained against a fixed target can also initialize
subsequent co-training to accelerate RL rollouts.

Existing systems improve supervision generation and drafter
optimization.
SpecForge~\cite{li2026specforgeflexibleefficientopensource}
separates target inference and drafter optimization through
distinct backends and parallelism strategies, alongside
training-kernel optimizations.
Speculators~\cite{speculators} supports on-demand hidden-state
generation and cached-feature training.
Both focus primarily on fixed-target training; adaptation to
an evolving actor lies outside the workflows described.
Target inference and drafter optimization differ in resource
requirements and processing rates, so lockstep execution can
leave one stage waiting.
Intermediate storage or buffering allows feature production
and consumption to be scheduled separately.
For a fixed target checkpoint, features can be generated during
training or prepared in advance and reused without a running
target service.

Motivated by the above observations and challenges, we aim
to build a unified framework for standalone drafter training
and online co-training.
The framework should share optimization and checkpointing
infrastructure while accommodating algorithm-specific
supervision and objectives.
For standalone training, it should decouple feature production,
batch preparation, and optimization.
For co-training, it should use acceptance feedback to control
collection and updates, coordinate weight publication, and
support idle-window training with explicit optimizer-step
budgets and completion tracking, including work that must
execute outside idle windows.

\section{SpeCo Design}
\label{sec:design}
SpeCo separates decisions about what to collect, when to train, and when to publish drafter weights from the execution of those decisions. This separation supports standalone training and online co-training, with drafter updates scheduled synchronously, during idle windows, or within an asynchronous RL pipeline.

\subsection{Unified Training Architecture}
\label{sec:architecture}
\begin{figure*}[t]
  \centering
  \setlength{\parskip}{0pt}
  \includegraphics[width=\textwidth]
    {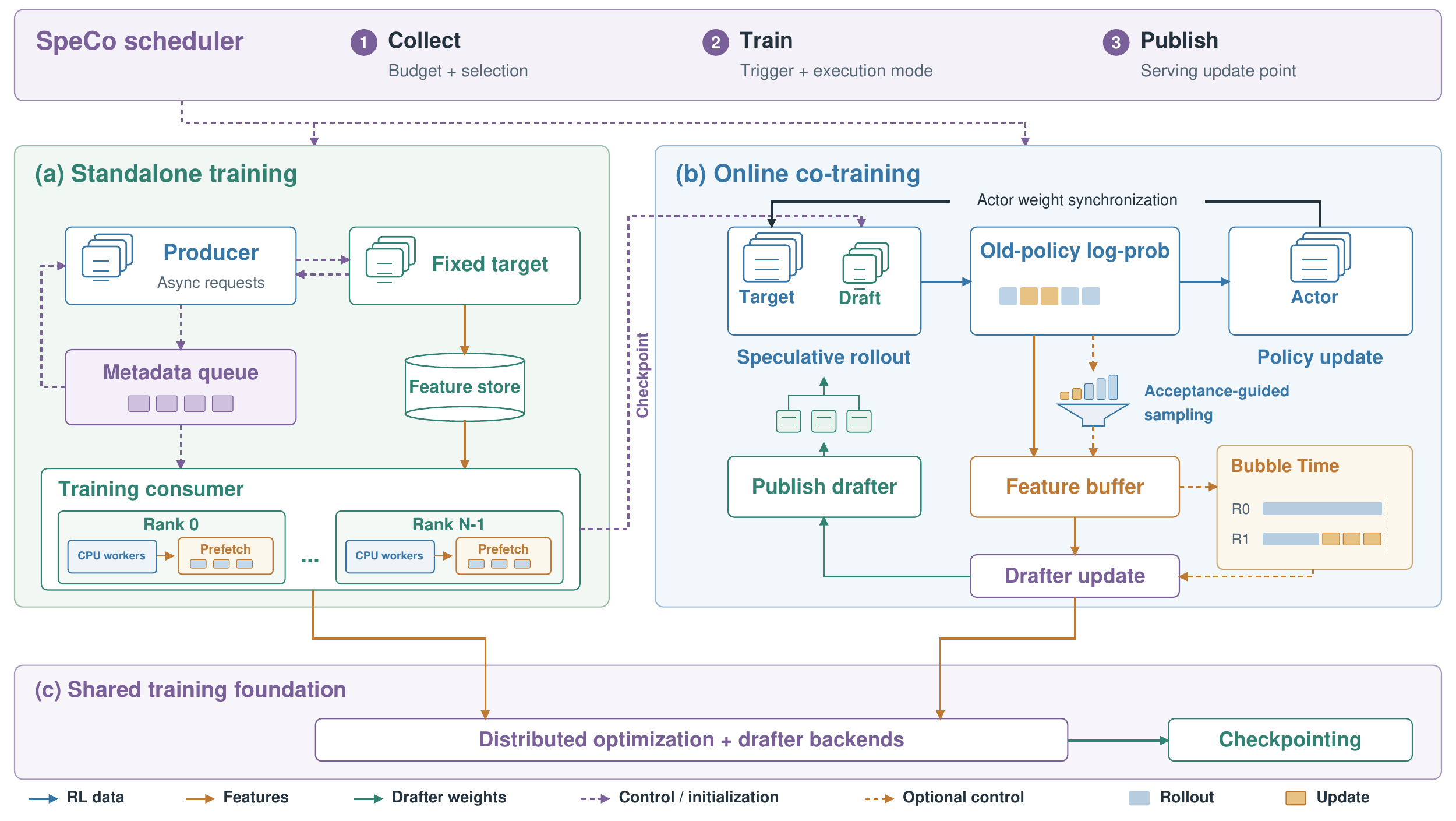}\par
  \caption{SpeCo overview. Standalone training (a) and online
co-training (b) share a scheduler and training foundation (c).
Orange dashed arrows denote optional execution paths.}
  \label{fig:system-architecture}
\end{figure*}

Figure~\ref{fig:system-architecture} illustrates SpeCo's unified
scheduling layer, workflow execution paths, and shared training
foundation. The standalone and online co-training workflows can
operate independently or sequentially, with a standalone checkpoint
initializing subsequent RL co-training.

\paragraph{Unified scheduling.}
Standalone training and online co-training differ in data
availability and resource timing. The scheduler turns these
conditions into collection, training, and publication plans,
which workflow-specific executors carry out.
It regulates producer progress using queue occupancy in
standalone training, and coordinates data readiness,
training budgets, and publication in co-training.
This avoids launching work before its prerequisites are
met and allows scheduling policies to change without
rewriting the drafter training backend.

\paragraph{Standalone pre-training.}
For fixed targets, a producer generates target supervision over
external data. Queues convey lightweight sample metadata and
feature references, while training workers fetch tensor payloads
directly. This asynchronous producer--consumer design decouples
feature generation from drafter optimization.

\paragraph{Online co-training.}
During RL, SpeCo captures target features during existing
old-policy log-probability computations, avoiding an additional
full-batch target forward pass. Drafter updates use buffered
features, optionally collected through acceptance-guided sampling,
and updated weights are published to rollout replicas through
a separate path from actor weight synchronization.

\paragraph{Shared training foundation.}
Both workflows reuse the same backend factory and base trainer
for optimization and checkpoint management. Backends define
algorithm-specific objectives, while workflows supply their
respective data pipelines and distributed execution configurations.
This maintains a reusable training core across fixed-target
pre-training and online adaptation.

\subsection{Co-train}
\label{sec:co-training}
Online co-training adapts the drafter to the policy as RL progresses. The policy is optimized by the original RL algorithm, while the drafter learns from the responses and target features produced along the way. Subsequent rollouts use the updated drafter for speculative decoding. SpeCo addresses the overhead and coordination requirements of this process through three mechanisms: metric-driven training control, Bubble Time, and asynchronous support.

\subsubsection{Metric-Driven Training Control}
\label{sec:metric-control}

\paragraph{Acceptance length as a shared control signal.}
SpeCo uses acceptance length for both sample selection and update
scheduling. For request $i$, with $R_i$ verification rounds and
$A_i$ accepted draft tokens, the serving engine reports
\begin{equation}
  a_i = 1 + \frac{A_i}{R_i}, \qquad R_i > 0,
  \label{eq:acceptance-length}
\end{equation}
where the leading $1$ accounts for the additional token emitted
by the target model per verification round. A lower $a_i$ reflects
weaker drafter--target agreement and serves as a task-agnostic
measure of sample difficulty. Invalid or missing measurements
are excluded from acceptance-based decisions.

\paragraph{Acceptance-guided hard-sample selection.}
Under a fixed collection budget, SpeCo ranks rollout responses
by $a_i$ and mixes hard, low-acceptance samples with uniformly
sampled rollout responses. The hard-sample fraction balances
targeted supervision on challenging predictions with broader
response coverage. Selection relies on existing generation
statistics and requires no additional target forward pass.

\paragraph{Adaptive freezing and resumption.}
SpeCo pauses feature collection and drafter updates when
adaptation gains plateau, while monitoring acceptance for
subsequent degradation. For each published version $v$, the
controller tracks two metrics: $Q_1(v)$, the mean acceptance
length after trimming the lowest and highest 5\% of requests,
and $Q_2(v)$, the mean over the lowest-acceptance 10\% of requests.
Tracking $Q_2(v)$ prevents overall averages from masking
degradation on hard requests. Relative gains are defined as
\begin{equation}
  g_k(v) =
  \frac{Q_k(v) - Q_k(v-1)}
       {\max\left(|Q_k(v-1)|, \epsilon\right)},
  \qquad k \in \{1,2\},
  \label{eq:version-gain}
\end{equation}
where $\epsilon > 0$ prevents division by zero. Gains are
recorded only after successful weight publication and sufficient
observations in both version windows. Because the target model
and request distributions evolve during RL, these metrics serve
as scheduling signals rather than causal estimates of update
benefit.

For each metric, the controller estimates confidence bounds
on the median of the latest $W$ valid version changes.
If both upper bounds remain below their respective thresholds
for $M$ consecutive decisions, feature collection and updates
pause while the current drafter continues serving.
Insufficient observations keep training active by default.

During a pause, sustained degradation in either metric relative
to the pre-freeze reference, or a prolonged absence of valid
observations, triggers resumption of feature collection and
drafter training.

Because higher acceptance length does not necessarily imply
net speedup, SpeCo also supports optional paired probes that
compare generation time before and after an update with the
target model and requests held fixed. A cost-recovery check
compares measured savings with adaptation costs to inform
update decisions. This optional check is disabled in our
experiments.

\subsubsection{Bubble Time}
\label{sec:bubble-time}
Synchronous rollout waits for all requests to complete, leaving
early-finishing workers idle while others continue generation.
Bubble Time exploits these idle windows to execute drafter training
on previously collected features, reducing the optimization burden
on the RL critical path without altering the prescribed training
budget.

\begin{figure}[!t]
  \centering
  \setlength{\parskip}{0pt}
  \includegraphics[width=\columnwidth]{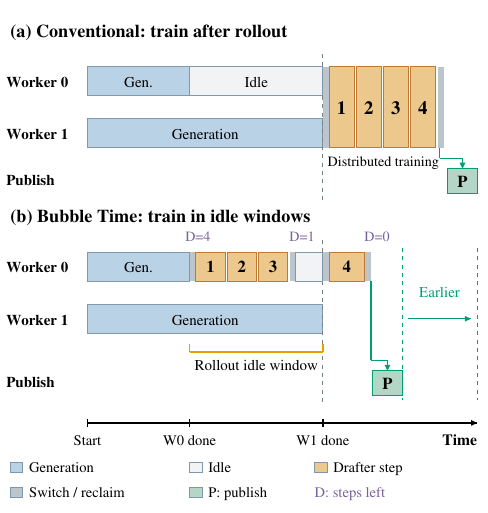}\par
  \caption{Schematic execution of conventional co-training (a)
and Bubble Time (b) with a four-step quota.
$D$: remaining optimizer steps; $P$: weight publication.}
  \label{fig:bubble-time-timeline}
\end{figure}

Figure~\ref{fig:bubble-time-timeline} compares standard co-training
with Bubble Time using the same snapshot and a four-step optimizer
quota. Standard co-training defers optimization until all workers
finish generation. In contrast, Bubble Time reassigns an
early-finishing worker (Worker~0) to drafter training once the
required resources are available, while Worker~1 continues
generation. Three optimizer steps fit within this idle window,
and a synchronous fallback completes the remaining step before
weight publication. The timeline illustrates the scheduling
workflow rather than measured speedups.

\paragraph{Training quota and publication.}
Each collected snapshot receives an optimization quota of $K$
steps. If idle window $j$ completes $k_j$ steps, the remaining
quota is
\begin{equation}
  D_j=\max\left(0,K-\sum_{\ell=1}^{j}k_\ell\right).
  \label{eq:bubble-debt}
\end{equation}
Weights become eligible for publication only when $D_j=0$.
If idle capacity is insufficient, a configurable synchronous
fallback completes overdue work. All remaining work and
publication must finish before the run concludes, with their
costs included in timing measurements. A quota is retired only
after all rollout replicas acknowledge the published weights.

\paragraph{Window admission and resource reclamation.}
Training starts only when lifecycle events and resource leases
confirm that every worker in the selected training group is idle.
Historical window lengths and measured step times guide the amount
of admitted work, with margins reserved for activation and cleanup.
When generation requires the resources, training yields at an
optimizer-step boundary to avoid disrupting collective communication;
any reclamation delay is included in execution cost.
The selected training group retains its optimizer and learning-rate
scheduler states across idle windows.

\paragraph{Workload matching.}
Batch size and gradient accumulation are adjusted when training
uses a subset of workers to preserve the effective global batch
size. Comparisons match optimizer-step budgets and sampling
policies, although different execution orders need not produce
bitwise-identical weights. Checkpointing is deferred until
outstanding training quotas and publications are completed.
The paired-probe cost check is not supported with Bubble Time;
runtime requirements are detailed in Section~\ref{sec:hardware}.

\subsubsection{Asynchronous Support}
\label{sec:async-rl}
Asynchronous RL overlaps rollout generation with policy training,
allowing requests to span weight updates. SpeCo coordinates
parameter synchronization and attributes acceptance statistics
to the drafter versions that produced them.

\paragraph{Drafter update timing.}
SpeCo captures features during old-policy log-probability
computations and trains the drafter after the policy update.
If a synchronization cycle contains multiple policy updates,
their features accumulate, and scheduled drafter training runs
after the final update. SpeCo then synchronizes target weights
and publishes drafter weights, waiting for publication to complete
before proceeding to the next step.

\paragraph{Coordinating requests with parameter changes.}
When freezing control is enabled, SpeCo stops request admission
at sampling boundaries, interrupts active generation through
runtime hooks, and waits for affected calls to return.
It then synchronizes target weights, executes any required
fixed-target probes, and publishes drafter weights.
Once all rollout replicas acknowledge the update, SpeCo records
the new serving version and resumes admission.
These synchronization pauses and any probes are included
in execution cost.

\paragraph{Requests spanning drafter versions.}
An interrupted request may resume generation under a different
drafter, producing a response that spans serving versions.
SpeCo records the serving version, verification rounds,
accepted and generated token counts, and elapsed time for
each segment. Acceptance statistics are aggregated by version
for freezing decisions, excluding segments with unknown versions.
Policy optimization and hard-sample collection continue to use
complete responses.

\paragraph{End-of-run handling.}
At the final training step, SpeCo stops launching inference
batches that training will no longer consume and waits for
submitted generation requests to finish before shutdown.
Timing measurements include this final drain.

\subsection{Standalone Training for a Fixed Target}
\label{sec:standalone-training}

SpeCo trains a drafter against a fixed target using stored
features or supervision generated during training.
Figure~\ref{fig:system-architecture}(a) shows how target inference,
feature delivery, and batch preparation are organized around
the training consumer.

\subsubsection{Asynchronous Producer--Consumer Execution}

\paragraph{Asynchronous producer.}
When features are not stored in advance, the producer issues
concurrent target-service requests through an event loop.
Blocking input preparation and publication run in background
threads, keeping the loop responsive.
Feature references and metadata are published in batches through
a Ray queue to reduce publication calls.

\paragraph{Independent training consumer.}
The consumer trains on scheduler-assigned samples independently
of target inference, allowing production and optimization to
proceed concurrently with different resource and parallelism
configurations.
With stored features, it runs without the producer or target
service.

\paragraph{Bounded buffering and asynchronous finalization.}
Bounded queues limit intermediate work, while the scheduler
pauses and resumes production using pending-sample watermarks.
Source features are released after successful CPU batch
preparation.
Training acknowledgments and metadata cleanup run in a bounded
background queue rather than blocking subsequent steps.

\subsubsection{Reference-Based Feature Delivery}

\paragraph{Decoupling features from metadata.}
Hidden-state tensors reside in shared files or a Mooncake store.
Only sample metadata and feature references pass through the
scheduler for tracking availability and assigning batches,
avoiding large tensor transfers through scheduling components.

\paragraph{Consumer-side feature loading.}
Each training rank directly loads its assigned features,
avoiding centralized loading of a global batch followed by
redistribution and allowing concurrent reads across ranks.
A common load-and-release interface supports both storage
backends with the same batch-preparation logic.

\subsubsection{Multiprocess Batch Preparation and Prefetching}

\paragraph{Multiprocess batch preparation.}
Each rank uses a CPU process pool to prepare scheduler-assigned
batches.
Workers read features, align hidden states with token positions,
and assemble batches through padding or packing as required.
This allows concurrent batch preparation without occupying the
training thread.

\paragraph{Scheduler-directed bounded prefetching.}
The scheduler assigns upcoming batches ahead of consumption.
Each rank dispatches their preparation to its process pool,
collects results in assignment order, and pins them in a
background thread.
The training loop can then consume prepared batches without
waiting for loading and assembly.
Prefetch depth bounds batches being prepared, pinned, or held
ready; preparation failures are checked across ranks before
training proceeds.

\section{Implementation}
\label{sec:implementation}
SpeCo is implemented on top of \texttt{verl}~\cite{hybridflow},
using PyTorch~\cite{pytorch} for optimization and
Ray~\cite{ray} for distributed orchestration.
A unified backend factory and base trainer encapsulate optimization,
learning-rate scheduling, and checkpointing. Workflow-specific
adapters supply training samples and execute scheduler plans,
enabling standalone pre-training and online co-training to share
algorithm backends while separating data pipelines and execution
schedules.

\subsection{Training Backends and Parallelism}
\label{sec:algorithms}
The backend factory integrates
EAGLE-1/2~\cite{eagle,eagle2},
EAGLE-3~\cite{eagle3},
DFlash~\cite{dflash},
DFlash~2,
DSpark~\cite{dspark},
Domino, and P-EAGLE~\cite{peagle},
with each backend encapsulating model-specific forward
computation and loss functions.
Drafter parallelism is configured independently of the actor,
supporting PyTorch FSDP2 and Distributed Data Parallel (DDP).
Batch-size and gradient-accumulation settings control the effective
global batch size across resource configurations.
Our evaluation focuses on DSpark; other backends are implemented
but not evaluated here.

\subsection{Runtime Integration}
\label{sec:backends}
For online co-training, SpeCo integrates feature collection,
drafter optimization, and weight publication into \texttt{verl}'s
training loop. Actor-side hooks capture target supervision during
existing old-policy log-probability computations and route it to
the shared trainer. Scheduler plans govern update timing and
publication without changing the actor's RL optimization objective.

Inference adapters support vLLM~\cite{vllm} and
SGLang~\cite{sglang}, converting engine-specific acceptance
metrics into common scheduling inputs and exposing independent
weight-update interfaces for the target and drafter models. Drafter weight publication therefore does not
require reloading target parameters. These adapters encapsulate
request coordination and cache handling, with the SGLang integration
also providing configurable rollout-side hidden-state capture.
All reported experiments use vLLM.

For standalone pre-training, the runtime uses Ray queues for
sample metadata and feature references, with shared files or
Mooncake~\cite{mooncake} storage for feature payloads. Rank-local CPU worker
pools prepare batches, while background pin-memory preparation
and bounded prefetching overlap data processing with accelerator
computation. The training entry point can also consume pre-generated
features without an active target inference service.

\subsection{Hardware Support and Scope}
\label{sec:hardware}
SpeCo provides CUDA GPU and Ascend NPU execution paths,
using NCCL and HCCL for device collectives, respectively,
and Gloo for CPU communication. Device-aware utilities manage
tensor placement and model or optimizer offloading between
CPU and accelerator memory.

The optional \textbf{Bubble Time} mode additionally requires
rollout lifecycle events and resource coordination with the
serving runtime. The selected training group retains optimizer
state across idle windows, making support dependent on runtime
integration rather than the training backend alone.
Software and hardware configurations used in the experiments
are detailed in Section~\ref{sec:setup}.

\begin{table*}[t]
  \caption{RL co-training performance for Qwen3-8B across execution
  modes and accelerator platforms. }
  \label{tab:rl-sync}
  \vskip 0.15in
  \centering
  \small
  \setlength{\tabcolsep}{5pt}
  \begin{tabular}{lllrrrrr}
    \toprule
    Mode & Platform & Method
    & \multicolumn{2}{c}{Rollout}
    & \multicolumn{2}{c}{E2E}
    & Acc.\ len. \\
    \cmidrule(lr){4-5}\cmidrule(lr){6-7}
    & & & Time (s) & Speedup & Time (s) & Speedup & \\
    \midrule
    Sync & NPU & Baseline
      & 189.6 & 1.00$\times$ & 294.0 & 1.00$\times$ & -- \\
    & & No-Train
      & 116.1 & 1.63$\times$ & 220.8 & 1.33$\times$ & 4.10 \\
    & & Train
      & 109.7 & 1.73$\times$ & 222.1 & 1.32$\times$ & \textbf{4.43} \\
    & & Train+Freeze
      & \textbf{106.4} & \textbf{1.78}$\times$ & \textbf{213.8} & \textbf{1.38}$\times$ & 4.36 \\
    \cmidrule(lr){2-8}
    & GPU & Baseline
      & 320.1 & 1.00$\times$ & 607.4 & 1.00$\times$ & -- \\
    & & No-Train
      & 178.6 & 1.79$\times$ & 467.8 & 1.30$\times$ & 3.30 \\
    & & Train
      & 170.7 & 1.87$\times$ & 464.4 & 1.31$\times$ & 3.40 \\
    & & Train+Freeze
      & 176.9 & 1.81$\times$ & 475.1 & 1.28$\times$ & 3.78 \\
    & & Train+Freeze+Bubble
      & \textbf{162.6} & \textbf{1.97}$\times$ & \textbf{458.9} & \textbf{1.32}$\times$ & \textbf{3.93} \\
    \midrule
    Async & NPU & Baseline
      & 109.6 & 1.73$\times$ & 214.9 & 1.37$\times$ & -- \\
    & & Train+Freeze
      & \textbf{70.8} & \textbf{2.68}$\times$ & \textbf{186.0} & \textbf{1.58}$\times$ & \textbf{4.65} \\
    \cmidrule(lr){2-8}
    & GPU & Baseline
      & 217.6 & 1.47$\times$ & 511.4 & 1.19$\times$ & -- \\
    & & Train+Freeze
      & \textbf{114.3} & \textbf{2.80}$\times$ & \textbf{404.3} & \textbf{1.50}$\times$ & \textbf{4.09} \\
    \bottomrule
  \end{tabular}
\end{table*}

\section{Evaluation}
\label{sec:evaluation}
We evaluate whether online drafter adaptation translates into end-to-end RL acceleration while maintaining learning progress, how metric-driven control and asynchronous execution affect that benefit, and whether the shared training foundation produces effective drafters for a fixed target.

\subsection{Experimental Setup}
\label{sec:setup}

\paragraph{Models, data, and hardware.}
We evaluate Qwen3-8B~\cite{qwen3} paired with a DSpark
drafter~\cite{dspark} and seven verification tokens,
trained on DAPO-Math-17k~\cite{dapo}.
NPU experiments run on a single node equipped with 16 NPUs,
whereas GPU evaluations use a single node with four GPUs.
Both platforms use target tensor parallelism of two.
GRPO~\cite{grpo} employs 64 prompts per batch, five responses
per prompt, a sampling temperature of $1.0$, prompt and
response length limits of 512 and 8,192 tokens, respectively,
and an actor learning rate of $10^{-6}$.
NPU and GPU runs execute for 200 and 100 RL steps,
respectively, with all serving powered by vLLM.

\paragraph{RL configurations.}
Across both platforms, we evaluate four core variants:
\textbf{Baseline}, which disables speculative decoding;
\textbf{No-Train}, which maintains a static initial drafter;
\textbf{Train}, which periodically updates the drafter;
and \textbf{Train+Freeze}, which incorporates metric-driven
freezing and hard-sample mixing.
GPU evaluations additionally test
\textbf{Train+Freeze+Bubble}, which schedules drafter
updates during rollout idle windows.

Online training collects 80 responses every five RL steps
on NPUs and every four RL steps on GPUs.
Each collected snapshot receives an optimization budget
of 20 steps, using a drafter learning rate of $10^{-5}$
and a per-device batch size of 10.
Hard-sample mixing selects 32 responses from the
lowest-acceptance 10\% of requests alongside 48 uniformly
sampled responses.
GPU configurations with and without Bubble Time use
identical update intervals and optimizer-step budgets.

\paragraph{Standalone comparison.}
We benchmark SpeCo against Speculators~\cite{speculators}
under matched target models, drafter architectures,
training datasets, and resource budgets.
Drafter acceptance lengths are evaluated on
GSM8K~\cite{gsm8k}, HumanEval~\cite{humaneval},
AIME~2025, MT-Bench~\cite{mtbench}, and
Magpie~\cite{magpie}.

\paragraph{Metrics.}
Table~\ref{tab:rl-sync} reports mean rollout and end-to-end
(E2E) training-step latencies over each comparison interval,
alongside acceptance length at its final step.
E2E latency includes online adaptation overhead but excludes
checkpoint I/O and validation costs.
All speedups are measured relative to the synchronous
non-speculative baseline on the same hardware.
Asynchronous rollout latency measures the exposed waiting
time for overlapped generation.
NPU validation tracks AIME-2024 top-1 accuracy every five
steps, whereas GPU learning curves report mean training
rewards.

\subsection{RL Co-Training}
\label{sec:rl-performance}

\begin{figure*}[t]
  \centering
  \setlength{\parskip}{0pt}
  \includegraphics[width=\textwidth]
    {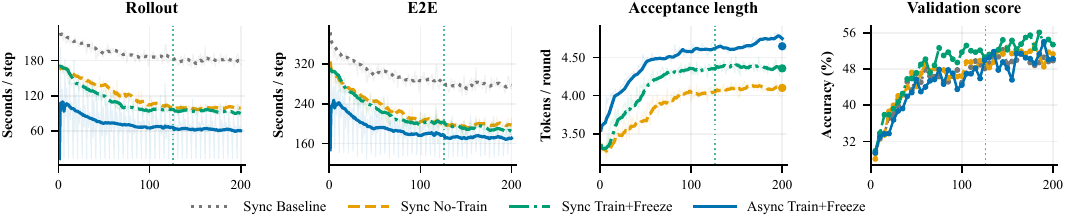}\par
  \caption{NPU co-training performance across execution modes.
  In the first three panels, thin and thick curves represent
  per-step values and trailing ten-step means, respectively;
  markers indicate final acceptance lengths.
  The vertical dashed line marks metric-driven freezing in
  synchronous Train+Freeze.}
  \label{fig:cotrain-npu}
\end{figure*}

\begin{figure*}[t]
  \centering
  \setlength{\parskip}{0pt}
  \includegraphics[width=\textwidth]
    {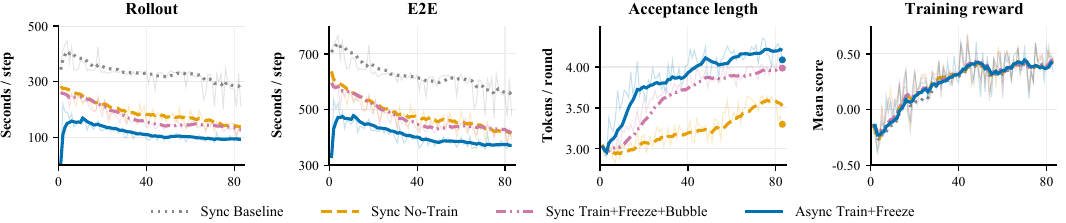}\par
  \caption{GPU co-training results across execution modes.
  Thin and thick curves represent per-step values and trailing
  ten-step means, respectively. Markers indicate final
  per-step acceptance lengths. Training reward is the mean
  rollout score.}
  \label{fig:cotrain-gpu}
\end{figure*}

Table~\ref{tab:rl-sync} summarizes co-training performance
across hardware platforms and execution modes.
Figures~\ref{fig:cotrain-npu} and~\ref{fig:cotrain-gpu}
relate timing changes to drafter acceptance and policy
learning.

\subsubsection{Synchronous RL}
\label{sec:rl-sync}

\paragraph{Generation speedups versus adaptation overhead.}
No-Train already delivers end-to-end (E2E) speedups of
$1.30\times$--$1.33\times$ across platforms.
Continuous Train improves drafter acceptance and rollout
speed, but E2E step time remains close to No-Train,
decreasing slightly on GPUs and increasing slightly on NPUs.
Thus, improving drafter quality alone is insufficient;
adaptation overhead must also be controlled to obtain
further E2E gains.

\paragraph{Metric-driven freezing.}
Train+Freeze achieves the highest synchronous NPU E2E
speedup of $1.38\times$.
Its final drafter update completes at step 125, after
which the adapted drafter serves the remaining 75 steps.
By executing 25 updates instead of 40, Train+Freeze reduces
optimizer steps and feature collection by 37.5\%.
Drafter quality remains stable: the ten-step mean acceptance
length is 4.35 immediately before the pause and 4.38 at
run completion (Figure~\ref{fig:cotrain-npu}).
Freezing therefore avoids further optimization while
preserving drafter alignment.

On GPUs, freezing is not triggered and provides no
reduction in drafter updates.
Train+Freeze reaches a higher final acceptance length than
Train (3.78 versus 3.40), but E2E step time increases by
2.3\%.
Because hard-sample mixing is also enabled, the acceptance
difference cannot be attributed to freezing.
This result motivates reducing exposed adaptation costs
when updates continue to execute.

\paragraph{Bubble Time scheduling.}
\label{sec:rl-bubble}
We compare GPU Train+Freeze with and without Bubble Time
under matched update intervals and optimizer-step budgets.
Synchronous fallback completes unfinished optimization
with a two-RL-step completion-lag limit.
Neither configuration triggers freezing, and both complete
460 optimizer steps.
Bubble Time executes 225 steps in rollout idle windows
and the remaining 235 through fallback, overlapping
48.9\% of the prescribed workload without reducing
completed training.

\begin{figure}[t]
  \centering
  \setlength{\parskip}{0pt}
  \includegraphics[width=\columnwidth]
    {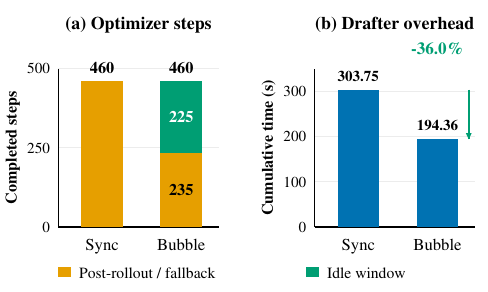}\par
  \caption{Bubble Time efficiency on GPUs.
  (a) Both configurations complete the same optimizer-step
  budget; 48.9\% of Bubble Time steps execute within rollout
  idle windows.
  (b) Cumulative synchronous drafter overhead decreases
  by 36.0\%.}
  \label{fig:bubble-overhead}
\end{figure}

As shown in Figure~\ref{fig:bubble-overhead}, cumulative
synchronous drafter overhead decreases by 36.0\%.
Mean E2E step time decreases by 3.4\%, while final acceptance length increases from
3.78 to 3.93.
Train+Freeze+Bubble achieves the lowest synchronous GPU
E2E time, corresponding to a $1.32\times$ speedup over
Baseline.
The overhead measurement directly demonstrates reduced
exposed adaptation cost; the total E2E difference also
includes changes in rollout time.

Bubble Time gains depend on available idle capacity.
In the evaluated NPU configuration, rollout idle windows
are too short for substantial overlap, and coordination
costs can offset the gains.
Bubble Time is therefore optional, allowing workloads
with limited idle capacity to retain synchronous updates.

\subsubsection{Colocated Asynchronous RL}
\label{sec:rl-async}

\paragraph{Combining overlap with speculative generation.}
Colocated asynchronous execution maintains a request pool
across RL steps, consuming completed responses without
waiting for all requests to finish.
Speculative decoding complements this scheduling by
reducing sequential target verification.
Compared with the asynchronous Baseline, Train+Freeze reduces
E2E step time by 13.5\% on NPUs and 20.9\% on GPUs.
Relative to synchronous non-speculative baselines,
asynchronous Train+Freeze achieves E2E speedups of
$1.58\times$ on NPUs and $1.50\times$ on GPUs, with rollout
speedups of $2.68\times$ and $2.80\times$, respectively.

\paragraph{Adaptation and learning behavior.}
Asynchronous Train+Freeze reaches final acceptance lengths
of 4.65 on NPUs and 4.09 on GPUs while retaining its timing
advantage.
The NPU run completes all 40 scheduled drafter updates
without triggering freezing, showing that continued
adaptation remains compatible with asynchronous execution.
NPU validation scores improve during training, including
after freezing in the synchronous run, while GPU
configurations show broadly similar training-reward
trends across variants
(Figures~\ref{fig:cotrain-npu}
and~\ref{fig:cotrain-gpu}).

\subsection{Standalone Drafter Training}
\label{sec:standalone-performance}
\label{sec:speculators}
\begin{figure}[t]
  \centering
  \setlength{\parskip}{0pt}
  \includegraphics[width=\columnwidth]{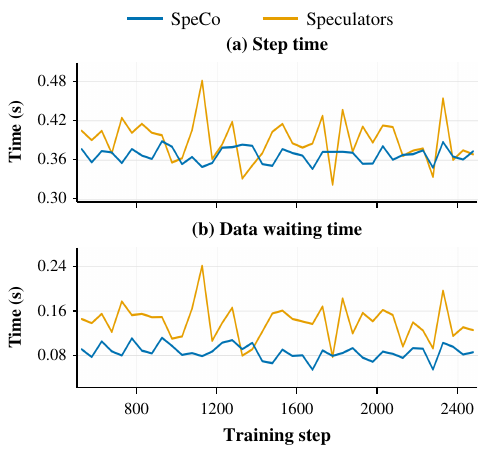}\par
  \caption{Standalone training timings of SpeCo and Speculators:
  (a) step time and (b) data waiting time, averaged over 50 steps.}
  \label{fig:standalone-training-time}
\end{figure}
\paragraph{Drafter quality.}
Table~\ref{tab:standalone-acceptance} compares the average
acceptance length after three epochs of standalone training.
SpeCo achieves results comparable to Speculators across all
five datasets on both GPU and NPU.
The absolute differences are within 0.08 tokens on GPU and
0.05 tokens on NPU, showing that SpeCo produces drafters
with similar acceptance lengths across both platforms.
\begin{table}[t]
    \centering
    \caption{Average acceptance length ($\tau$) after three
    epochs of standalone drafter training.}
    \label{tab:standalone-acceptance}
    \vskip 0.15in
    \setlength{\tabcolsep}{3pt}
    \resizebox{\columnwidth}{!}{%
        \begin{tabular}{@{}llccccc@{}}
            \toprule
            Platform & Framework
            & GSM8K & HumanEval & AIME~2025 & MT-Bench & Magpie \\
            \midrule
            \multirow{2}{*}{GPU}
            & Speculators & 5.81 & 4.72 & 4.97 & 3.19 & 2.75 \\
            & SpeCo       & 5.80 & 4.73 & 4.89 & 3.12 & 2.74 \\
            \midrule
            \multirow{2}{*}{NPU}
            & Speculators & 5.79 & 4.78 & 4.89 & 3.07 & 2.91 \\
            & SpeCo       & 5.82 & 4.81 & 4.90 & 3.12 & 2.94 \\
            \bottomrule
        \end{tabular}%
    }
\end{table}

\paragraph{Standalone training efficiency.}
Figure~\ref{fig:standalone-training-time} compares step time and
data waiting time, with each point averaged over 50 steps.
SpeCo exhibits smaller fluctuations and a slightly lower average
step time than Speculators, together with generally lower data
waiting time.
Its pipeline separates not only data preparation from training,
but also the stages within data preparation.
The producer issues concurrent vLLM prefill requests to obtain
target features, while consumer-side CPU workers independently
load, align, and assemble previously generated features into
batches.
Prefetching allows these stages to proceed ahead of batch
consumption, rather than requiring target inference and batch
processing to execute sequentially within each training step.
This design helps reduce exposed data waiting time and maintain
more stable step times.

\section{Conclusion}
\label{sec:conclusion}
SpeCo unifies standalone drafter training and online RL co-training through shared training infrastructure and workflow-specific scheduling. For fixed targets, asynchronous producer--consumer execution, reference-based feature delivery, and bounded prefetching yield drafters whose acceptance lengths are within 0.08 tokens of Speculators across five datasets and two platforms. For RL, SpeCo reuses rollout responses and old-policy computation, and uses acceptance-guided control, Bubble Time, and coordinated weight publication to keep the drafter aligned with the evolving actor at limited cost.

On Qwen3-8B, most of the synchronous end-to-end gain comes from speculative decoding itself (No-Train reaches $1.30$--$1.33\times$), and adaptation changes E2E time by at most 3.2\% in either direction relative to a fixed drafter (Table~\ref{tab:rl-sync}). Adaptation nonetheless raises acceptance length and rollout speedup, and metric-driven freezing reduces drafter updates by 37.5\% on NPUs while retaining the adapted drafter. In asynchronous RL, Train+Freeze achieves E2E speedups of $1.50\times$ on GPUs and $1.58\times$ on NPUs over the synchronous non-speculative baselines, combining asynchronous scheduling, speculative decoding, and adaptation. On GPUs, Bubble Time overlaps 48.9\% of drafter optimization steps with rollout idle windows and reduces synchronous drafter overhead by 36.0\%.

These results are from single runs on Qwen3-8B with DAPO-Math-17k, GRPO, and vLLM; Bubble Time is evaluated on GPUs with synchronous execution only, and the asynchronous setting has no No-Train run. Evaluating larger models, other RL workloads, longer horizons, and the full standalone-to-co-training workflow remains future work.

\bibliographystyle{mlsys2025}
\bibliography{references}

\section*{AI Usage Disclosure}
\label{sec:ai-usage-disclosure}
We used OpenAI Codex to assist with research ideation, code generation, and manuscript preparation. Specifically, Codex helped discuss and refine system design ideas, generate portions of the implementation code, and polish portions of the manuscript. The authors reviewed the AI-generated content. All final research and design decisions were made by the authors, who take full responsibility for the correctness, originality, and integrity of the code, experimental results, research claims, and manuscript.

\end{document}